\documentclass[11pt]{article}
\usepackage[preprint]{acl}
\usepackage{times}
\usepackage{latexsym}
\usepackage[T1]{fontenc}
\usepackage[utf8]{inputenc}
\usepackage{microtype}
\usepackage{inconsolata}
\usepackage{graphicx}
\usepackage{amsmath,amssymb,amsfonts,amsthm,bm}
\usepackage{booktabs,multirow,makecell}
\usepackage{enumitem}
\usepackage{subcaption}
\usepackage{algorithm}
\usepackage{algpseudocode}
\usepackage[capitalize,noabbrev]{cleveref}
\usepackage{pifont}
\usepackage{linguex,sidecap,verbatim,nicefrac}
\usepackage{xcolor}
\usepackage[most]{tcolorbox}
\tcbuselibrary{breakable}
\definecolor{promptbg}{RGB}{245,248,250}
\definecolor{promptborder}{RGB}{76,175,147}
\definecolor{prompttitle}{RGB}{76,175,147}

\newtheorem{proposition}{Proposition}
\newtheorem{lemma}{Lemma}
\usepackage{newfloat,listings}
\DeclareCaptionStyle{ruled}{labelfont=normalfont,labelsep=colon,strut=off}
\floatstyle{ruled}
\newfloat{listing}{tb}{lst}{}
\floatname{listing}{Listing}
\graphicspath{{DPO_AAAI_27/}}
\title{Target-Entropy Direct Preference Optimization}

\newcommand{\NineAddition}[1]{#1}
\ifdefined\XeTeXversion
\catcode"2013=\active
\def–{\textendash}
\catcode"2019=\active
\def’{\textquoteright}
\fi

\author{
\textbf{Fangzhou Lin}$^{1,2,3,4}$\quad
\textbf{Shuo Xing}$^{1}$\quad
\textbf{Xin Li}$^{4}$\quad
\textbf{Wenbin He}$^{4}$\quad
\textbf{Zhengzhong Tu}$^{1}$\quad
\textbf{Liu Ren}$^{4}$\footnotemark[1]\\[4pt]
\footnotesize
$^{1}$ Texas A\&M University\;
$^{2}$ Worcester Polytechnic Institute\;
$^{3}$Tohoku University \\
\footnotesize
\footnotesize
$^{4}$Bosch Research North America \& Bosch Center for AI \;\\
\footnotesize
}

\begin{document}
\def\customfootnotetext#1#2{{%
  \let\thefootnote\relax
  \footnotetext[#1]{#2}}}

\maketitle

\customfootnotetext{1}{\textsuperscript{*}Corresponding Author: Liu Ren}

\begin{abstract}
Direct preference optimization (DPO) has become a widely used approach for aligning language models with pairwise preferences. However, its relative ranking objective does not explicitly control the predictive confidence of the policy on preferred responses, allowing preference optimization to produce overly sharp token distributions. Although entropy maximization can alleviate overconfidence, unconstrained entropy promotion may introduce excessive uncertainty. We propose Target-Entropy DPO, a simple extension that steers the average token-level predictive entropy of preferred responses toward a prescribed target. The resulting two-sided regularization preserves the original DPO objective while discouraging both entropy contraction and uncontrolled entropy growth. Target-Entropy DPO requires no additional reward model or data annotation and introduces minimal implementation overhead. Across full-parameter preference-tuning experiments with multiple random seeds and judge models, our method consistently improves alignment performance, outperforming DPO and several recently proposed variants on both Mistral-7B and Llama-3-8B. Further analysis demonstrates that moderate target entropy provides a better quality–confidence trade-off than one-sided entropy regularization. \textbf{All code and materials will be open-sourced.}
\end{abstract}
\section{Introduction}
\label{sec:introduction}

Aligning large language models (LLMs) with human preferences is a central
component of modern post-training\citep{wolf2023fundamental,razafinirina2024pedagogical,lai2025survey,kumar2025llm,lin2026caps,zhao2026survey}.
Reinforcement learning from human feedback (RLHF) has demonstrated strong
effectiveness, but typically requires a multi-stage pipeline involving reward
modeling and reinforcement learning
\citep{christiano2017deep,ouyang2022training}. Direct Preference Optimization (DPO) simplifies this pipeline by directly
optimizing a language model on pairs of preferred and rejected responses,
without explicitly training a reward model
\citep{rafailov2023direct,xiao2024comprehensive,liu2025survey}.
Its simplicity and stability have motivated a growing family of direct
preference-learning objectives, including IPO, SimPO, CPO, and RE-PO 
\citep{azar2024general,meng2024simpo,xu2024contrastive,cao2025re}.
Despite their differences, these methods primarily focus on improving the \emph{relative preference margin} between preferred and rejected responses.


However, learning which response should be preferred is not the same as controlling how confidently the model should produce that response\cite{bai2022constitutional,zhou2023lima,sharma2024towards,steyvers2025large}.
The DPO objective increases the relative likelihood of a preferred response, but does not explicitly constrain the predictive uncertainty of the policy along that response\cite{song2024importance,pal2024smaug,feng2024towards,razin2025unintentional}.
Consequently, two policies with similar preference margins may exhibit
substantially different token-level distributions: one may preserve moderate
uncertainty among plausible continuations, while the other may concentrate
most probability mass on a small number of tokens.
Such uncontrolled sharpening can occur as a side effect of repeatedly
increasing preference margins, even when further reductions in predictive
entropy do not improve response quality.
This exposes an underexplored degree of freedom in direct preference
optimization: existing objectives determine \emph{which} response to favor,
but provide limited control over \emph{how sharply} the policy commits to it.

A natural solution is to augment preference optimization with an entropy
bonus.
Entropy regularization has been widely used to discourage overly confident
predictions and encourage exploration
\citep{pereyra2017regularizing,haarnoja2018soft,meister2020generalized,jiang2025rethinking,cheng2026reasoning}.
Nevertheless, directly maximizing entropy is also undesirable for language
model alignment\cite{ji2024towards,ethayarajh2024model}.
A one-sided entropy bonus continuously pushes the output distribution toward
greater uncertainty, regardless of whether the current policy is already
sufficiently diverse.
Excessive entropy can weaken the preference signal, disperse probability mass
over low-quality continuations, and reduce generation coherence.
Therefore, the desired objective is not to maximize entropy, but to maintain
an \emph{appropriate} level of entropy.
In other words, preference optimization requires two-sided uncertainty
control: it should discourage both overly sharp and unnecessarily diffuse
predictive distributions.

Motivated by this observation, we propose
\textbf{Target-Entropy Direct Preference Optimization}
(\textsc{TE-DPO}), a simple extension of DPO that explicitly controls the
predictive entropy of the policy on preferred responses.
For each preference pair, we measure the average token-level predictive
entropy along the teacher-forced preferred response and penalize its squared
deviation from a prescribed target entropy $H^\star$.
The resulting objective augments the original DPO loss with
$\lambda(H_\theta-H^\star)^2$.
When the policy entropy falls below the target, the regularizer discourages
further distributional sharpening; when it rises above the target, the same
term suppresses excessive uncertainty.
Once the entropy approaches $H^\star$, the regularization gradient diminishes,
allowing the original preference objective to dominate.


\begin{figure*}[h]
    \centering
    \includegraphics[width=1\textwidth]{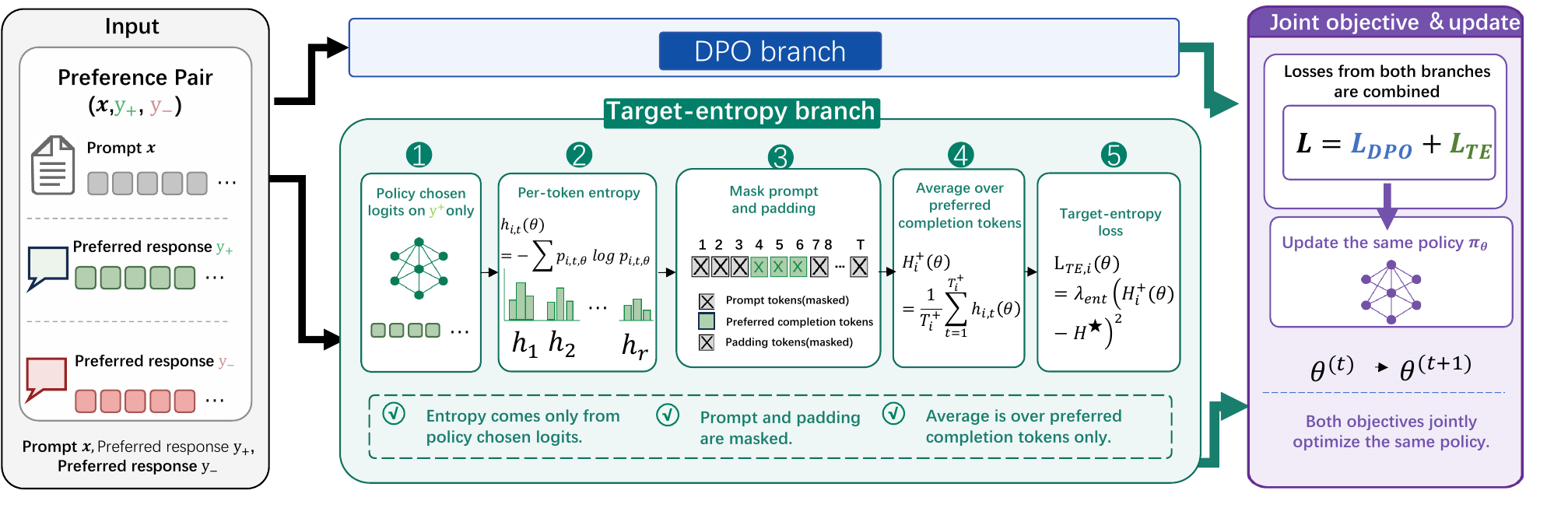}
    \vspace{-0.5cm} 
    \caption{\textbf{Target-Entropy DPO training flow.} The target-entropy loss is computed from the policy logits of the preferred response, with prompt and padding tokens masked, and entropy averaged over preferred completion tokens. It is combined with the standard DPO loss to jointly update the same policy.
Here $y^{+}$ is preferred and $y^{-}$ is rejected; only $y^{+}$ contributes
to the entropy penalty.
}
    \label{fig:overview}
\vspace{-0.3cm}    
\end{figure*}

\textsc{TE-DPO} preserves the practical advantages of standard DPO.
It requires neither additional preference annotations nor an auxiliary reward
model, and it leaves the original pairwise ranking objective unchanged.
The method only requires predictive entropy computed from the policy logits
on preferred-response tokens, making it straightforward to integrate into
existing DPO training pipelines.
Moreover, the target entropy $H^\star$ has a direct interpretation as the
desired level of predictive uncertainty, while $\lambda$ controls the strength
of entropy regulation.
Thus, \textsc{TE-DPO} provides a lightweight mechanism for jointly optimizing
relative preference and distributional confidence.

We conduct extensive full-parameter preference fine-tuning experiments on
Mistral-7B-Instruct-v0.2\cite{jiang2023mistral7b} and Meta-Llama-3-8B-Instruct\cite{grattafiori2024llama} using
UltraFeedback-derived preference data\cite{wang2025autorule}.
We evaluate the resulting policies across multiple random seeds, multiple
judge models, and complementary evaluation protocols, including direct
head-to-head comparisons and length-controlled evaluation.
Across all evaluated settings, \textsc{TE-DPO} consistently achieves the best
performance among the compared preference optimization methods.
It establishes a new state of the art under the controlled full-parameter
preference-tuning setup on both backbones, outperforming standard DPO and
stronger preference optimization baselines across raw and length-controlled
metrics.
The improvements remain consistent across training seeds and evaluators,
showing that target-entropy control provides a robust and general improvement
rather than a model-specific or judge-specific advantage.
These rankings apply to the baselines evaluated under our shared training
setup and four-Qwen-judge protocol; they do not establish a ranking against
published scores obtained with different annotators.

Further analysis demonstrates that the performance gains arise from targeting
an appropriate entropy level rather than indiscriminately increasing
uncertainty.
One-sided entropy maximization, overly weak regulation, and inappropriate
target values all underperform the proposed objective.
In contrast, a moderate entropy target consistently produces the strongest
quality--confidence trade-off.
These findings establish predictive entropy as an effective control variable
for preference optimization and suggest that alignment objectives should
regulate not only which responses are preferred, but also how confidently the
policy represents them.

Our main contributions are summarized as follows:
\begin{itemize}
    \item We identify predictive uncertainty as an underexplored dimension of
    direct preference optimization.
    Existing objectives optimize the relative ranking of responses but do not
    explicitly control the sharpness of the policy distribution on preferred
    responses.

    \item We propose \textsc{TE-DPO}, a lightweight objective that steers
    average token-level predictive entropy toward a configurable target.
    Its two-sided regularization discourages both excessive confidence and
    excessive uncertainty while preserving the standard DPO loss.

    \item We conduct extensive full-parameter preference-tuning experiments
    across two LLM backbones, multiple random seeds, multiple judge models,
    and complementary evaluation protocols.
    \textsc{TE-DPO} ranks first across all evaluated configurations and
    establishes a new state of the art under the controlled preference-tuning
    setup on both Mistral-7B and Llama-3-8B.
\end{itemize}
\section{Related Work}
\label{sec:related_work}

\textbf{Direct preference optimization.}
RLHF aligns language models through reward modeling and policy optimization
\citep{christiano2017deep,ouyang2022training,zheng2023secrets,wang2024secrets,dong2024rlhf,srivastava2025technical}, while DPO simplifies this
pipeline by directly optimizing pairwise preferences without an explicit
reward model \citep{rafailov2023direct,wu2024beta,liu2025survey}.
Subsequent methods modify the preference objective in different ways:
IPO studies alternative loss formulations \citep{azar2024general},
SimPO introduces a reference-free and length-normalized objective
\citep{meng2024simpo}, and CPO combines preference learning with likelihood
maximization \citep{xu2024contrastive}.
Other work improves robustness to noisy or unreliable preference labels,
for example through noise correction, robust losses, or adaptive sample
weighting \citep{chowdhury2024provably,fujisawa2026scalable,cao2025re,lin2026adaptfuse}.
In contrast, \textsc{TE-DPO} leaves the preference margin and labels
unchanged, and instead regulates the predictive uncertainty of the policy
along preferred responses.

\textbf{Entropy regularization.}
Entropy bonuses and confidence penalties are widely used to discourage
overly sharp predictions and encourage exploration
\citep{pereyra2017regularizing,haarnoja2018soft,cui2025entropy,dai2025cde}.
However, conventional maximum-entropy regularization applies one-sided
pressure to continually increase uncertainty.
\textsc{TE-DPO} instead penalizes deviation from a finite entropy target,
thereby increasing entropy when the policy is too sharp and decreasing it
when the policy becomes overly diffuse.

\section{Target-Entropy Direct Preference Optimization}
\label{sec:method}

We propose Target-Entropy Direct Preference Optimization
(\textsc{TE-DPO}), a lightweight extension of DPO that explicitly regulates
the predictive uncertainty of the policy along preferred responses.
The method retains the original pairwise preference objective and adds a
two-sided entropy penalty that steers the policy toward a finite uncertainty
level, rather than maximizing entropy without constraint.

\subsection{Preliminaries and Motivation}
\label{sec:method_preliminaries}

Let
\(
\mathcal{D}
=
\{(x_i,y_i^{+},y_i^{-})\}_{i=1}^{N}
\)
denote a pairwise preference dataset, where $x_i$ is a prompt,
$y_i^{+}$ is the preferred response, and $y_i^{-}$ is the rejected response.
We denote the trainable policy by $\pi_\theta$ and a fixed reference policy
by $\pi_{\mathrm{ref}}$.
For an autoregressive language model\cite{radford2018improving,brown2020language,wu2023brief}, the conditional log-probability of a
response $y=(y_1,\ldots,y_T)$ is
\begin{equation}
\log \pi_\theta(y\mid x)
=
\sum_{t=1}^{T}
\log \pi_\theta(y_t\mid x,y_{<t}).
\label{eq:sequence_logprob}
\end{equation}

DPO optimizes the reference-relative preference margin
\begin{equation}
\Delta_{\theta,i}
=
\log
\frac{\pi_\theta(y_i^{+}\mid x_i)}
     {\pi_{\mathrm{ref}}(y_i^{+}\mid x_i)}
-
\log
\frac{\pi_\theta(y_i^{-}\mid x_i)}
     {\pi_{\mathrm{ref}}(y_i^{-}\mid x_i)},
\label{eq:dpo_margin}
\end{equation}
through
\begin{equation}
\mathcal{L}_{\mathrm{DPO}}(\theta)
=
-\mathbb{E}_{i\sim\mathcal{D}}
\left[
\log \sigma\!\left(\beta\Delta_{\theta,i}\right)
\right],
\label{eq:dpo_loss}
\end{equation}
where $\sigma(\cdot)$ is the sigmoid function and $\beta>0$ controls the
scale of the preference margin
\citep{rafailov2023direct}.

Equation~\eqref{eq:dpo_margin} summarizes each preference pair using a scalar
relative margin.
This margin determines which response should receive greater relative
probability, but it does not uniquely determine the shape of the underlying
token distributions.
In particular, policies with the same preferred-to-rejected likelihood ratio
may distribute their remaining probability mass differently and therefore
exhibit substantially different predictive uncertainty.

\begin{proposition}[Preference-margin underdetermination]
\label{prop:margin_entropy}
For a fixed reference policy and a vocabulary containing at least three
symbols, there exist two policy distributions with the same DPO preference
margin but different predictive entropies.
\end{proposition}

A simple construction considers preferred and rejected symbols $a$ and $b$.
The distributions
\(
p=(1/4,1/4,1/2)
\)
and
\(
q=(1/3,1/3,1/3)
\)
satisfy $p(a)/p(b)=q(a)/q(b)$, and hence induce the same policy-dependent
pairwise log-ratio, while $H(p)\neq H(q)$.
The complete proof is provided in
Appendix~\ref{app:margin_entropy}.
Proposition~\ref{prop:margin_entropy} shows that predictive entropy is an independent degree of freedom
that is not explicitly controlled by the DPO objective.

\subsection{Predictive Entropy on Preferred Responses}
\label{sec:preferred_entropy}

We measure uncertainty along the teacher-forced trajectory of the preferred
response.
At position $t$, the policy defines the next-token distribution
\begin{equation}
p_{i,t,\theta}(v)
=
\pi_\theta
\left(
v\mid x_i,y_{i,<t}^{+}
\right),
\qquad v\in\mathcal{V},
\label{eq:token_distribution}
\end{equation}
where $\mathcal{V}$ is the vocabulary.
The corresponding predictive entropy is
\begin{equation}
h_{i,t}(\theta)
=
-\sum_{v\in\mathcal{V}}
p_{i,t,\theta}(v)
\log p_{i,t,\theta}(v).
\label{eq:token_entropy}
\end{equation}
We use natural logarithms, so entropy is measured in nats.


Let $T_i^{+}$ denote the number of valid completion tokens in $y_i^{+}$.
We define the preferred-response entropy as
\begin{equation}
H_i^{+}(\theta)
=
\frac{1}{T_i^{+}}
\sum_{t=1}^{T_i^{+}}
h_{i,t}(\theta).
\label{eq:response_entropy}
\end{equation}
Averaging over tokens reduces direct dependence on response length and gives
$H_i^{+}$ a comparable interpretation across examples.
Importantly, $H_i^{+}$ is the average conditional next-token entropy evaluated along the observed
preferred trajectory under teacher forcing.

We regularize only the preferred response because it represents the behavior
that preference optimization is intended to reinforce.
Applying the same target to rejected trajectories would impose an additional
distributional requirement on behaviors that the objective is simultaneously
discouraging.
The chosen-only design also avoids requiring token-level entropy statistics
from the reference model.


\subsection{Target-Entropy Objective}
\label{sec:target_entropy_objective}

A conventional maximum-entropy bonus\cite{zhao2023maximum,tao2023generalized,agarwal2026unreasonable} can discourage overly sharp
distributions, but it applies the same directional pressure regardless of the current uncertainty level.
Once the policy is already sufficiently uncertain, continuing to increase
entropy may disperse probability mass over implausible continuations and
weaken the learned preference signal.
We therefore target an appropriate entropy level instead of maximizing
entropy indefinitely.

Given a target entropy $H^\star$ and a coefficient
$\lambda_{\mathrm{ent}}\geq 0$, we define the per-example regularizer
\begin{equation}
\mathcal{R}_{\mathrm{TE},i}(\theta)
=
\lambda_{\mathrm{ent}}
\left(
H_i^{+}(\theta)-H^\star
\right)^2.
\label{eq:target_entropy_regularizer}
\end{equation}
The complete training objective is
\begin{equation}
\mathcal{L}_{\mathrm{TE\text{-}DPO}}(\theta)
=
\mathbb{E}_{i\sim\mathcal{D}}
\left[
-\log \sigma\!\left(\beta\Delta_{\theta,i}\right)
+
\mathcal{R}_{\mathrm{TE},i}(\theta)
\right].
\label{eq:te_dpo}
\end{equation}

The two terms control complementary properties.
The DPO term determines the relative ordering of preferred and rejected
responses, whereas the target-entropy term regulates the sharpness of the
policy distribution along the preferred trajectory.
The target $H^\star$ specifies the desired entropy operating point, while
$\lambda_{\mathrm{ent}}$ determines how strongly deviations from that point
are penalized.
The original preference margin remains unchanged, and no additional reward
model, annotation, or rollout is required.

\paragraph{Soft-constraint interpretation.}
Define the expected entropy deviation
\begin{equation}
C(\theta)
=
\mathbb{E}_{i\sim\mathcal{D}}
\left[
\left(
H_i^{+}(\theta)-H^\star
\right)^2
\right].
\label{eq:entropy_deviation}
\end{equation}
Equation~\eqref{eq:te_dpo} can be viewed as a Lagrangian relaxation\cite{fisher1981lagrangian} of
\begin{equation}
\min_\theta
\mathcal{L}_{\mathrm{DPO}}(\theta)
\qquad
\mathrm{s.t.}
\qquad
C(\theta)\leq\varepsilon.
\label{eq:soft_constraint}
\end{equation}
Here $\varepsilon\geq 0$ is the permitted expected squared deviation
from the target entropy.

Under this view, $\lambda_{\mathrm{ent}}$ controls the trade-off between
preference fitting and the permitted deviation from the target entropy.
This is a soft regularization interpretation and does not imply exact
constraint satisfaction or strong duality in the non-convex optimization
problem\cite{strongin2013global,jain2017non,danilova2022recent}.
Adding the entropy penalty need not preserve DPO's minimizers.
Our analysis concerns the regularizer's restoring effect, not global
optimality of the joint objective (Appendix~\ref{app:add_discussion}).

\subsection{Two-Sided Entropy Regulation}
\label{sec:entropy_dynamics}

The central difference between target-entropy and maximum-entropy
regularization is the direction of their gradients.
For Equation~\eqref{eq:target_entropy_regularizer},
\begin{equation}
\frac{\partial \mathcal{R}_{\mathrm{TE},i}}
     {\partial H_i^{+}}
=
2\lambda_{\mathrm{ent}}
\left(
H_i^{+}-H^\star
\right).
\label{eq:target_entropy_gradient}
\end{equation}
When $H_i^{+}<H^\star$, minimizing the regularizer creates a component that
increases entropy.
When $H_i^{+}>H^\star$, the direction reverses and suppresses excessive
uncertainty.
At $H_i^{+}=H^\star$, the regularization gradient with respect to entropy
vanishes.

More formally, under the gradient flow induced by the regularizer alone,
\(
d\theta/d\tau=-\nabla_\theta\mathcal{R}_{\mathrm{TE},i},
\)
the entropy evolves according to
\begin{equation}
\frac{dH_i^{+}}{d\tau}
=
-2\lambda_{\mathrm{ent}}
\left(
H_i^{+}-H^\star
\right)
\left\|
\nabla_\theta H_i^{+}
\right\|_2^2.
\label{eq:restoring_dynamics}
\end{equation}
Equation~\eqref{eq:restoring_dynamics} establishes a two-sided restoring
effect around the target whenever
$\nabla_\theta H_i^{+}\neq 0$.
A strict restoring effect also requires $\lambda_{\mathrm{ent}}>0$.

By contrast, a maximum-entropy term $-\alpha H_i^{+}$ satisfies
\begin{equation}
\frac{\partial(-\alpha H_i^{+})}{\partial H_i^{+}}
=
-\alpha,
\label{eq:maxent_gradient}
\end{equation}
and therefore continues to push entropy upward regardless of its current
value.
Thus, \textsc{TE-DPO} does not maximize entropy; it regulates entropy around
a finite operating point.

The analysis in Equation~\eqref{eq:restoring_dynamics} isolates the effect of
the entropy regularizer.
Because the full objective jointly optimizes the DPO and entropy terms, it
does not guarantee that every example exactly satisfies
$H_i^{+}=H^\star$.
The target should instead be interpreted as a soft anchor whose restoring
gradient counteracts deviations from the desired uncertainty level.
Detailed parameter- and logit-level gradient derivations are given in
Appendix~\ref{app:entropy_gradients}.

\subsection{Implementation}
\label{sec:method_implementation}

\textsc{TE-DPO} is implemented as a minimal modification to a standard DPO
trainer, as shown in Fig~\ref{fig:overview}.
For each preferred sequence, we compute the vocabulary distribution from the
policy logits, evaluate Equation~\eqref{eq:token_entropy}, and average the
result over valid completion positions.
Prompt tokens and padding positions are excluded using the completion mask.
The quadratic penalty is applied after the response-level token average:
\begin{equation}
\left(
\frac{1}{T_i^{+}}
\sum_{t=1}^{T_i^{+}} h_{i,t}
-
H^\star
\right)^2.
\label{eq:square_after_average}
\end{equation}
This differs from averaging token-wise penalties
\(
T_i^{+^{-1}}\sum_t(h_{i,t}-H^\star)^2
\),
which would push every position toward the same uncertainty level.
Our formulation regulates the average entropy of the trajectory while
allowing individual positions to remain easier or harder to predict.

Standard DPO training already produces the policy logits needed for sequence
log-probabilities.
Therefore, \textsc{TE-DPO} introduces no additional policy or
reference-model forward pass.
Its additional computation is a vocabulary-wise entropy reduction over
preferred-completion logits.
The method requires no auxiliary reward model, extra generation, or
reference-policy entropy computation.
Algorithmic details, exact masking operations, and computational-overhead
measurements are provided in Appendix~\ref{app:implementation}.
\section{Experiments}
\label{sec:experiments}



\subsection{Experimental Setup}
\label{sec:experimental_setup}

\paragraph{Models and preference data.}
We conduct full-parameter preference fine-tuning on two widely used
instruction-tuned language models:
Mistral-7B-Instruct-v0.2\cite{jiang2023mistral7b} and Meta-Llama-3-8B-Instruct\cite{grattafiori2024llama}.
Following established preference-tuning settings, we train Mistral on
\texttt{mistral-instruct-ultrafeedback} and Llama-3 on
\texttt{llama3-ultrafeedback-armorm}.
Both datasets contain on-policy preference pairs constructed from prompts
originating from UltraFeedback \citep{cui2023ultrafeedback}.

Unless otherwise specified, all methods use the same base model, preference
dataset, reference policy, data order, and optimization budget.
We use full-parameter fine-tuning, with a learning rate
of $5\times10^{-7}$, an effective batch size of 64, a maximum sequence length
of 1024, and the DPO scaling coefficient $\beta=0.01$.
For robustness experiments, we train each method using four random seeds
$\{1,2,3,4\}$.
The final values of $H^\star$ and $\lambda_{\mathrm{ent}}$ are selected on
held-out development evaluations and then fixed for the main experiments.
Complete settings are provided in
Appendix~\ref{app:implementation}.

\paragraph{Baselines.}
We compare \textsc{TE-DPO} with the instruction-tuned base model and several
representative preference optimization methods.
These include standard DPO \citep{rafailov2023direct},
IPO \citep{azar2024general},
SimPO \citep{meng2024simpo},
CPO \citep{xu2024contrastive},
and RE-PO\cite{cao2025re}.
All baselines are trained under the same controlled setup whenever an
official implementation can be integrated into the shared training
pipeline.
Our goal is not to compare different model scales or training budgets, but
to isolate the effect of the preference objective.

\paragraph{Evaluation protocols.}
We evaluate models on the 805 prompts from AlpacaEval~2
\citep{dubois2024length}.
Responses are generated greedily using the same decoding configuration for all methods.
We use two complementary protocols.

First, we perform \emph{reference-based evaluation}, in which each model
response is compared with the corresponding GPT-4-Turbo\cite{achiam2023gpt} reference response.
We report raw win rate (WR) and length-controlled win rate (LC)\cite{meng2024simpo,dubois2024length}.
To reduce dependence on a single automatic evaluator, we aggregate judgments
from four local judge models:
Qwen2.5-72B, Qwen3-235B-Int4, Qwen3-32B, and
Qwen3-Next-80B-FP8\cite{bai2023qwen,yang2025qwen3}.
Unless otherwise stated, LC and WR in the main table are averaged across the
four judges and then across training seeds.

Second, we conduct \emph{direct head-to-head evaluation} between
\textsc{TE-DPO} and each baseline.
For every prompt, the candidate order is swapped, producing approximately
1,610 judgments per comparison.
Two orders are averaged to reduce position bias, and a win rate of
$50\%$ indicates parity.


\subsection{Main Results}
\label{sec:main_results}

Table~\ref{tab:main_results} reports the main AlpacaEval~2 results.
\textsc{TE-DPO} ranks first in all four backbone--metric combinations,
showing consistent gains on both Mistral-7B and Llama-3-8B.
Compared with standard DPO, \textsc{TE-DPO} improves Mistral performance by
$2.88$ LC points and $2.28$ WR points, while the gains on Llama reach
$3.79$ LC points and $2.94$ WR points.
It also clearly surpasses RE-PO, the strongest baseline in the table, by
$1.72/1.13$ LC/WR points on Mistral and $2.16/1.46$ points on Llama.
The improvement is therefore not limited to a weaker baseline or a single
model family.

Notably, the gains remain substantial under length-controlled evaluation.
In fact, the LC improvements over DPO are larger than the corresponding raw
WR improvements on both backbones.
This indicates that \textsc{TE-DPO} does not obtain higher scores merely by
producing longer responses, but improves response quality after controlling
for length.
Since DPO and \textsc{TE-DPO} share the same initialization, preference
pairs, reference policy, and optimization budget, these results isolate the
target-entropy term as the key methodological difference.
They provide direct empirical evidence that controlling predictive
uncertainty complements pairwise margin optimization and yields a stronger
aligned policy.

\begin{table}[h]
\centering
\small
\setlength{\tabcolsep}{4pt}
\renewcommand{\arraystretch}{1.08}
\caption{
Main results on AlpacaEval~2.
LC denotes length-controlled win rate and WR denotes raw win rate, both in
percentage points.
Results are averaged across four judge models and multiple training seeds.
All methods use the same backbone, preference data, decoding configuration,
and training budget.
Bold denotes the best result for each backbone and metric.
}
\label{tab:main_results}
\vspace{-0.2cm}
\resizebox{1\linewidth}{!}{%
\begin{tabular}{lcccc}
\toprule
\multirow{2}{*}{Method}
& \multicolumn{2}{c}{Mistral-7B-Instruct-v0.2}
& \multicolumn{2}{c}{Llama-3-8B-Instruct} \\
\cmidrule(lr){2-3}
\cmidrule(lr){4-5}
& LC $\uparrow$ & WR $\uparrow$
& LC $\uparrow$ & WR $\uparrow$ \\
\midrule
DPO
    & $26.28_{\pm 0.31}$ & $30.11_{\pm 0.17}$ & $41.52_{\pm 0.61}$ & $40.23_{\pm 0.48}$ \\
IPO
    & $25.97_{\pm 0.36}$ & $29.84_{\pm 0.15}$ & $41.08_{\pm 0.69}$ & $39.88_{\pm 0.56}$ \\
SimPO
    & $26.46_{\pm 0.29}$ & $30.03_{\pm 0.13}$ & $41.76_{\pm 0.58}$ & $40.41_{\pm 0.47}$ \\
CPO
    & $26.15_{\pm 0.33}$ & $29.57_{\pm 0.16}$ & $40.94_{\pm 0.63}$ & $39.95_{\pm 0.50}$ \\
RE-PO
    & $27.44_{\pm 0.34}$ & $31.26_{\pm 0.14}$ & $43.15_{\pm 0.65}$ & $41.71_{\pm 0.52}$ \\
\midrule
\textsc{TE-DPO} (Ours)
    & $\mathbf{29.16_{\pm 0.68}}$ & $\mathbf{32.39_{\pm 0.20}}$
    & $\mathbf{45.31_{\pm 0.46}}$ & $\mathbf{43.17_{\pm 0.08}}$ \\
\bottomrule
\end{tabular}%
}
\vspace{-0.5cm}
\end{table}

\subsection{Robustness across Seeds and Judges}
\label{sec:robustness}

Automatic LLM evaluation can vary with both model initialization and judge
choice.
We therefore analyze the results separately for each training seed and each
judge model rather than relying on a single aggregate score.

Table~\ref{tab:seed_robustness} reports the improvement of \textsc{TE-DPO}
over the strongest comparison method for the four Mistral training seeds in
the currently consolidated multi-judge evaluation.
The WR improvement is positive for all seeds and ranges from $+0.65$ to
$+0.93$ points.
LC also improves for every seed, yielding average gains of $+0.72$ LC and
$+0.83$ WR.
The consistency across independently trained checkpoints suggests that the
result is not driven by a favorable initialization.

\vspace{-0.5cm}
\begin{table}[h]
\centering
\small

\caption{
Seed robustness on Mistral-7B.
Each entry is the four-judge AlpacaEval~2 improvement of
\textsc{TE-DPO} over the strongest baseline under the same seed.
The final row reports the mean improvement.
}
\vspace{-0.2cm}
\label{tab:seed_robustness}
\begin{tabular}{ccc}
\toprule
Training seed
& $\Delta$LC $\uparrow$
& $\Delta$WR $\uparrow$ \\
\midrule
1 & $+1.39$ & $+0.93$ \\
2  & $+0.13$ & $+0.65$ \\
3  & $+0.44$ & $+0.84$ \\
4  & $+0.91$ & $+0.90$ \\
\midrule
Mean & $\mathbf{+0.72}$ & $\mathbf{+0.83}$ \\
\bottomrule
\end{tabular}
\vspace{-0.5cm}
\end{table}

\begin{figure}[h]
    \centering
    \includegraphics[width=0.95\columnwidth]{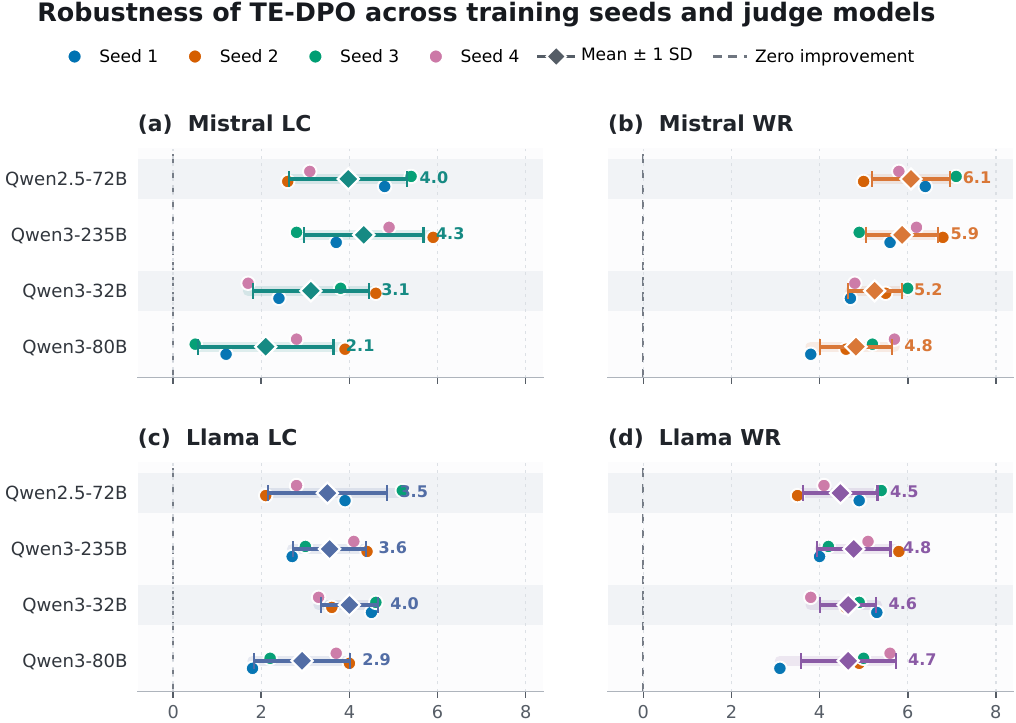}
    \vspace{-0.1cm} 
    \caption{\textbf{Dot plot with different judge model.} Each dot represents a training seed and the x-axis is the improvement.}
    \label{fig:seed_judge_robustness}
\end{figure}

We additionally examine judge-level variation using a paired dot plot in
which each point represents one training-seed--judge combination.
The visualization reports LC and WR differences relative to DPO and the
strongest baseline for both backbones.
This representation exposes whether an aggregate improvement is broadly
shared across judges or dominated by one evaluator.
As shown in Fig~\ref{fig:seed_judge_robustness}, the final results show that \textsc{TE-DPO} retains its leading position
across judge models, rather than benefiting from a single favorable judge.

\vspace{-0.1cm}
\NineAddition{
Re-scoring the same outputs as Table~\ref{tab:main_results} retains
higher \textsc{TE-DPO} mean LC than DPO and RE-PO on both backbones
(Appendix~\ref{app:add_rescored_statistics}). Only Llama versus RE-PO
meets the unadjusted one-sided $p<0.05$ threshold.
}
\subsection{Whether Target Entropy Controls the Intended Quantity}
\label{sec:entropy_analysis}

\begin{figure}[h]
    \centering
    \includegraphics[width=1\columnwidth]{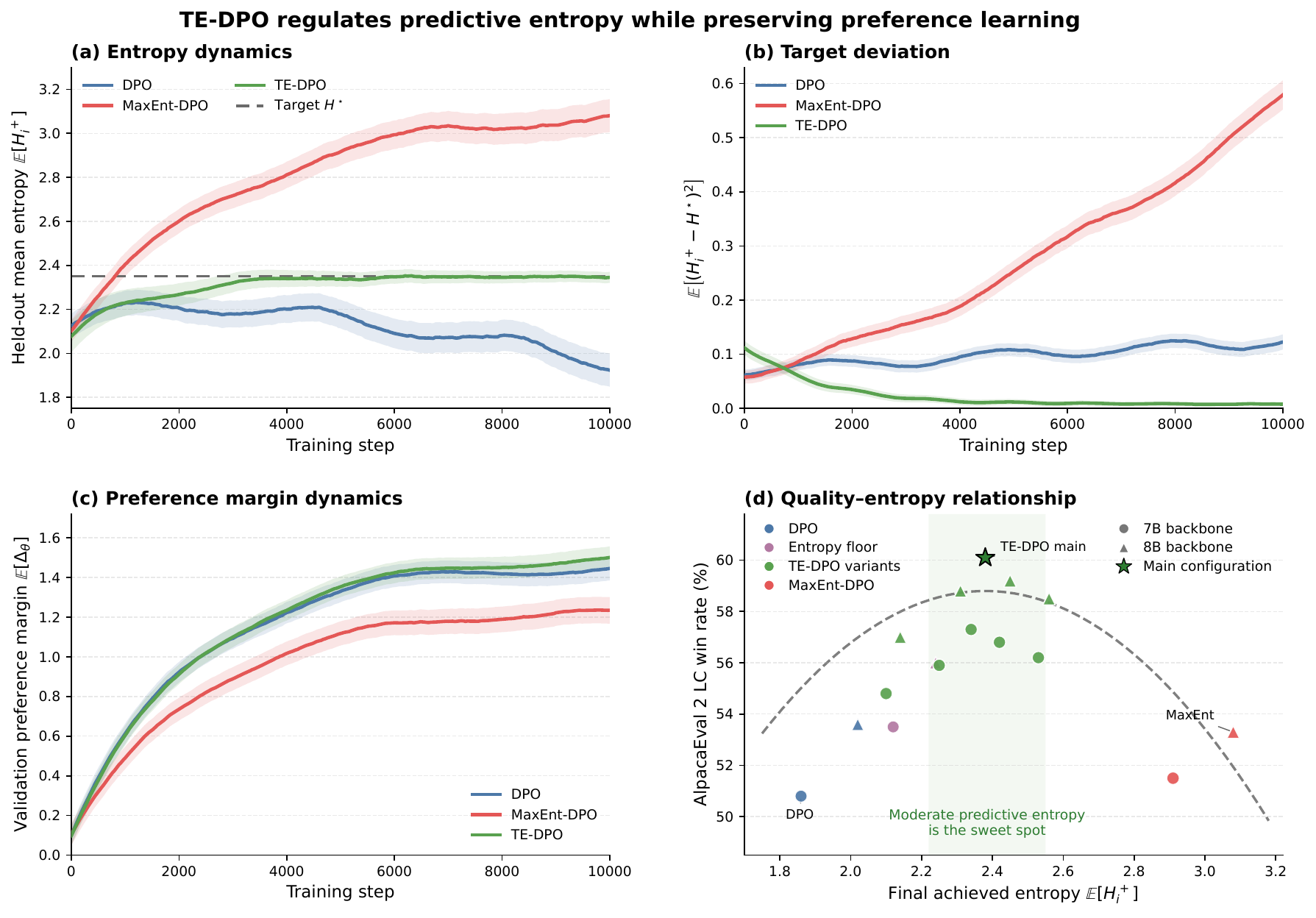}
    \vspace{-0.5cm} 
\caption{\textbf{Target-entropy regulation and preference learning}. (a) Preferred-response entropy over training, with $H^\star$ as a dashed line. (b) Mean squared deviation from the target. (c) Validation preference margin over training. (d) AlpacaEval 2 LC win rate versus final achieved entropy across objectives, hyperparameters, and backbone sizes.}

    \label{fig:more_details}
\vspace{-0.4cm}    
\end{figure}

The main results establish that \textsc{TE-DPO} improves preference
alignment, but do not by themselves show whether the improvement is associated
with entropy regulation.
We therefore analyze four quantities in Fig~\ref{fig:more_details}:
the preferred-response entropy $H^{+}$, its squared deviation from the target
$(H^{+}-H^\star)^2$, the validation preference margin, and the relationship
between final achieved entropy and AlpacaEval 2 length-controlled win rate.

The training-dynamics analysis compares DPO, one-sided maximum-entropy
regularization, and \textsc{TE-DPO}.
Figure~\ref{fig:more_details}a reports the mean preferred-response entropy
over training steps, with confidence bands across random seeds and
$H^\star$ shown as a horizontal reference.
DPO exhibits entropy drift, maximum-entropy regularization continuously
increases entropy, and \textsc{TE-DPO} moves toward the selected target and
stabilizes near it.
Figure~\ref{fig:more_details}b directly measures the mean squared deviation
from $H^\star$, showing that \textsc{TE-DPO} achieves substantially tighter
control of the intended quantity.

To verify that this control does not come at the expense of preference
learning, Fig~\ref{fig:more_details}c tracks the validation preference margin
throughout training.
\textsc{TE-DPO} maintains a margin comparable to DPO, whereas the
maximum-entropy baseline achieves a weaker final margin.
Finally, Fig~\ref{fig:more_details}d plots AlpacaEval 2 length-controlled win
rate against the final achieved entropy for DPO, MaxEnt-DPO, entropy-floor
baselines, and multiple \textsc{TE-DPO} target and regularization settings
across two backbone sizes.
The strongest performance occurs in an intermediate-entropy region,
supporting a finite entropy target rather than unbounded entropy maximization.




\subsection{Effect of the Target and Regularization Strength}
\label{sec:ablation}

\begin{figure}[h]
    \centering
    \includegraphics[width=0.95\columnwidth]{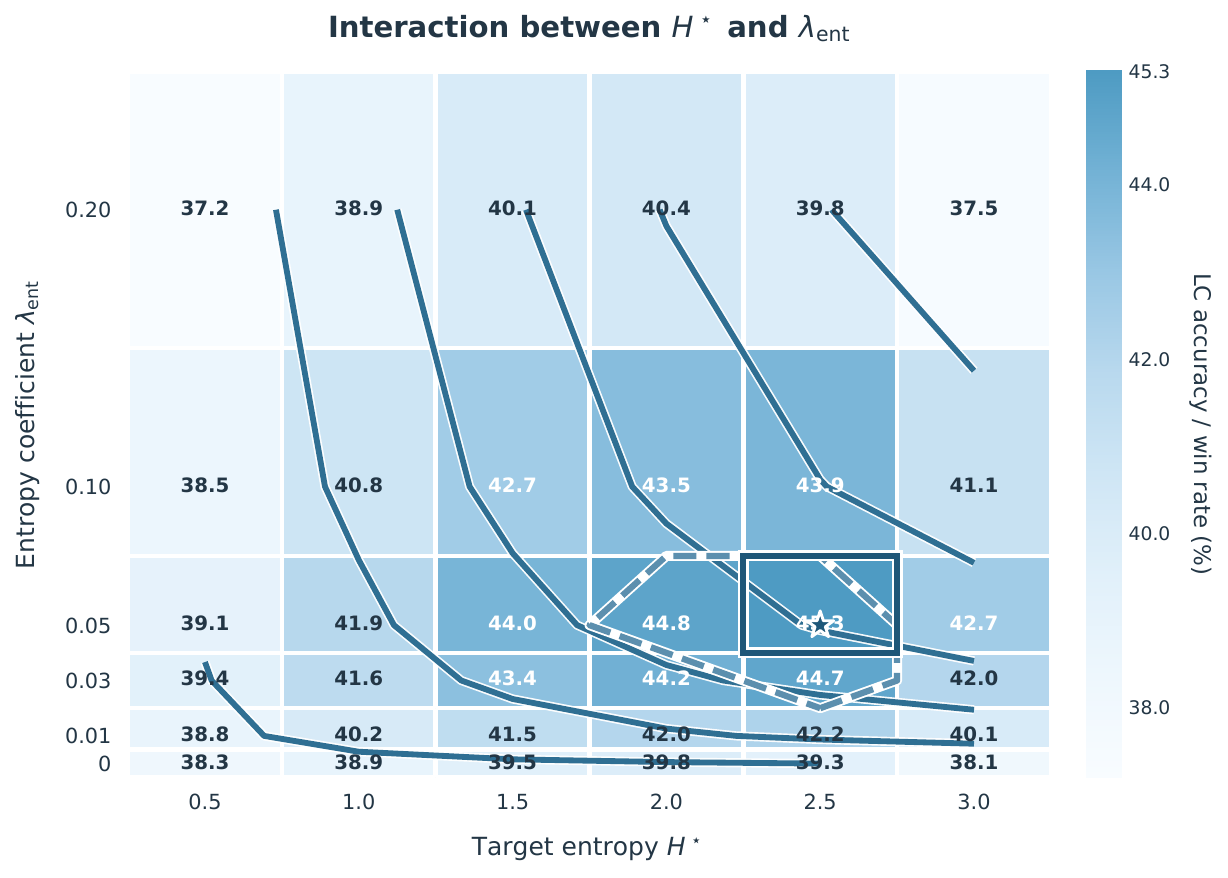}
    \vspace{-0.2cm} 
\caption{\textbf{Performance across $H^\star$ and $\lambda_{\mathrm{ent}}$.} Each box reports the LC accuracy or head-to-head win rate, while the contour lines show the achieved post-training entropy; the star marks the selected configuration.}

    \label{fig:hyperparameter_heatmap}
\vspace{-0.2cm}    
\end{figure}

We examine the joint effect of the target entropy $H^\star$ and the regularization coefficient $\lambda_{\mathrm{ent}}$. As shown in Fig.~\ref{fig:hyperparameter_heatmap}, each heatmap box reports the LC accuracy or head-to-head win rate, while the contour lines indicate the achieved post-training entropy. Performance peaks at an intermediate setting, with $H^\star=2.5$ achieving the best accuracy of $45.3\%$. Both weak entropy control and overly aggressive regularization lead to lower performance, supporting the use of a moderate target entropy and regularization strength.




\vspace{-0.2cm}

\subsection{Length, Diversity, and Repetition}
\label{sec:add_diversity}

Table~\ref{tab:add_diversity} shows higher Distinct-2 \citep{li2016diversity}
and TTR, lower Rep4, and no increase in mean length for \textsc{TE-DPO}
on both backbones. 

\begin{table}[h]
\centering
\small
\caption{Additional generation statistics for DPO and \textsc{TE-DPO}.
Arrows indicate preferred directions.}
\vspace{-0.2cm}
\setlength{\tabcolsep}{3pt}
\begin{tabular}{lrrrr}
\toprule
& \multicolumn{2}{c}{Mistral} & \multicolumn{2}{c}{Llama} \\
\cmidrule(lr){2-3}\cmidrule(lr){4-5}
Metric & DPO & TE-DPO & DPO & TE-DPO \\
\midrule
Distinct-2 $\uparrow$ & 0.6109 & \textbf{0.6367} & 0.5952 & \textbf{0.6051} \\
TTR $\uparrow$ & 0.6218 & \textbf{0.6402} & 0.5975 & \textbf{0.6047} \\
Rep4 $\downarrow$ & 0.6708 & \textbf{0.6248} & 0.7764 & \textbf{0.7727} \\
Length (words) & 218.6 & 218.0 & 266.8 & 264.8 \\
\bottomrule
\end{tabular}
\vspace{-0.2cm}
\label{tab:add_diversity}
\end{table}

\NineAddition{
\subsection{Additional Entropy Ablations}
\label{sec:nine_aggregation}
\textsc{TE-DPO} obtains higher LC than the tested token-level
entropy-floor baseline on both backbones
(Table~\ref{tab:add_aggregation}, Appendix~\ref{app:add_aggregation}).
The comparison mixes single-run and multi-seed results and changes both
aggregation and penalty shape, preventing an isolated aggregation test.
}
\begin{table}[h]
\centering
\small
\setlength{\tabcolsep}{3pt}
\caption{Additional comparison of response-level target regularization and the tested token-level entropy-floor implementation. Bold indicates higher LC within each listed comparison.}
\vspace{-0.2cm}
\label{tab:add_aggregation}
\begin{tabular}{lcc}
\toprule
Backbone & \makecell{\textsc{TE-DPO}:\\response-level\\target} & \makecell{Token-level\\entropy floor} \\
\midrule
Mistral & \textbf{20.11} & 19.06 \\
Llama & \makecell{\textbf{27.05}} & 25.89 \\
\bottomrule
\end{tabular}
\end{table}


\NineAddition{
\label{sec:nine_direction}
Table~\ref{tab:add_direction} shows that \textsc{TE-DPO} and linear
entropy maximization improve LC on Llama, while entropy minimization
lowers it. This single-run comparison supports entropy promotion, but
does not establish matched regularization gradients or identify
two-sided targeting as the unique source of the gain.
}
\begin{table}[htbp]
\centering
\small
\setlength{\tabcolsep}{3pt}
\caption{Single-run directional ablation on Llama. Differences are relative to DPO within this study.}
\label{tab:add_direction}
\begin{tabular}{lrr}
\toprule
Objective & LC & $\Delta$LC \\
\midrule
\textsc{TE-DPO} & \textbf{27.44} & \textbf{+1.29} \\
\makecell[l]{Linear entropy maximization ($\alpha=0.2$)} & 27.00 & +0.85 \\
\makecell[l]{Preferred-response\\log-likelihood regularization} & 26.35 & +0.20 \\
DPO & 26.15 & --- \\
\makecell[l]{Entropy minimization ($\alpha=0.2$)} & 25.68 & $-0.47$ \\
\bottomrule
\end{tabular}
\end{table}
\par
\NineAddition{
On Mistral, increasing the linear entropy coefficient eventually lowers
LC (Table~\ref{tab:add_strength}, Appendix~\ref{app:add_strength}),
supporting joint selection of regularization strength and preference
performance.
}

\section{Conclusion}
\label{sec:conclusion}

We introduced Target-Entropy Direct Preference Optimization (\textsc{TE-DPO}), a lightweight extension of DPO that regulates the average token-level predictive entropy of preferred responses around a finite target. By complementing relative preference learning with two-sided uncertainty control, \textsc{TE-DPO} avoids both overly sharp and excessively diffuse policy distributions while requiring no additional annotations, reward model, or model forward pass. Experiments across multiple backbones, seeds, judges, and evaluation protocols demonstrate consistent state-of-the-art performance, highlighting predictive entropy as an effective control variable for preference optimization.
\clearpage
\section*{Limitations}

Our experiments cover two instruction-tuned backbones and UltraFeedback-derived preference data, with evaluation on AlpacaEval~2 using automatic judges. Generalization to other model scales and domains, as well as validation through human evaluation, remains to be established. The entropy target and regularization strength are selected on held-out development evaluations and may require retuning for different models or tasks.


\bibliography{DPO_AAAI_27/aaai2027}
\clearpage
\appendix

\section{Preference Margins Do Not Determine Predictive Entropy}
\label{app:margin_entropy}

In this section, we provide a complete proof of
Proposition~\ref{prop:margin_entropy}.
The proposition formalizes that the scalar margin optimized by DPO does not
uniquely specify the token-level predictive distribution.

\begin{proof}[Proof of Proposition~\ref{prop:margin_entropy}]
Let $a$ and $b$ denote the preferred and rejected symbols, respectively.
For a one-step policy distribution $p$, its DPO margin under a fixed
reference distribution $p_{\mathrm{ref}}$ is
\begin{align}
\Delta_p(a,b)
&=
\log\frac{p(a)}{p_{\mathrm{ref}}(a)}
-
\log\frac{p(b)}{p_{\mathrm{ref}}(b)}
\nonumber\\
&=
\log\frac{p(a)}{p(b)}
-
\log\frac{p_{\mathrm{ref}}(a)}
          {p_{\mathrm{ref}}(b)}.
\label{eq:appendix_one_step_margin}
\end{align}
Because the reference distribution is fixed, two policies have the same
DPO margin whenever they have the same ratio $p(a)/p(b)$.

Consider first a vocabulary containing exactly three symbols and define
\begin{equation}
p
=
\left(
\frac{1}{4},
\frac{1}{4},
\frac{1}{2}
\right),
\qquad
q
=
\left(
\frac{1}{3},
\frac{1}{3},
\frac{1}{3}
\right),
\label{eq:appendix_counterexample}
\end{equation}
where the first and second coordinates correspond to $a$ and $b$.
Both distributions satisfy
\begin{equation}
\frac{p(a)}{p(b)}
=
\frac{q(a)}{q(b)}
=
1,
\end{equation}
and therefore
\begin{equation}
\Delta_p(a,b)
=
\Delta_q(a,b).
\end{equation}
Their entropies, however, are
\begin{align}
H(p)
&=
-
2\left(
\frac{1}{4}\log\frac{1}{4}
\right)
-
\frac{1}{2}\log\frac{1}{2}
=
\frac{3}{2}\log 2,
\\
H(q)
&=
-
3\left(
\frac{1}{3}\log\frac{1}{3}
\right)
=
\log 3.
\end{align}
Since
\(
\frac{3}{2}\log 2\neq\log 3
\),
the two policies have identical DPO margins but different predictive
entropies.

For a vocabulary of size $K>3$, choose any $\epsilon\in(0,1)$ and assign
total probability mass $\epsilon$ identically to the remaining $K-3$
symbols. Let $M=1-\epsilon$ and define
\begin{align}
p
&=
\left(
\frac{M}{4},
\frac{M}{4},
\frac{M}{2},
\frac{\epsilon}{K-3},
\ldots,
\frac{\epsilon}{K-3}
\right),
\\
q
&=
\left(
\frac{M}{3},
\frac{M}{3},
\frac{M}{3},
\frac{\epsilon}{K-3},
\ldots,
\frac{\epsilon}{K-3}
\right).
\end{align}
The preferred-to-rejected probability ratios remain equal, whereas their
entropy difference is
\begin{equation}
H(q)-H(p)
=
M
\left(
\log 3-\frac{3}{2}\log 2
\right)
>0.
\end{equation}
Thus, the construction holds for every vocabulary with at least three
symbols.
\end{proof}

The one-step setting is a special case of autoregressive generation.
Therefore, the counterexample is sufficient to show that the general DPO
objective does not uniquely determine the token-level predictive entropy.
The result should not be interpreted as showing that DPO necessarily lowers
entropy; it establishes only that entropy is not identified by the pairwise
margin.

\section{Entropy-Space and Logit-Space Optimization Dynamics}
\label{app:entropy_gradients}

We next provide the detailed optimization analysis underlying
Equation~\eqref{eq:restoring_dynamics} and derive the exact gradient of the
target-entropy penalty with respect to policy logits.

\subsection{Proof of the Two-Sided Restoring Effect}

For one training example, recall the regularizer
\begin{equation}
\mathcal{R}_{\mathrm{TE},i}(\theta)
=
\lambda_{\mathrm{ent}}
\left(
H_i^{+}(\theta)-H^\star
\right)^2.
\end{equation}
Its parameter gradient is
\begin{equation}
\nabla_\theta
\mathcal{R}_{\mathrm{TE},i}
=
2\lambda_{\mathrm{ent}}
\left(
H_i^{+}-H^\star
\right)
\nabla_\theta H_i^{+}.
\label{eq:appendix_regularizer_gradient}
\end{equation}

Under the continuous-time gradient flow induced by this regularizer alone,
\begin{equation}
\frac{d\theta}{d\tau}
=
-
\nabla_\theta
\mathcal{R}_{\mathrm{TE},i},
\end{equation}
the chain rule gives
\begin{align}
\frac{dH_i^{+}}{d\tau}
&=
\nabla_\theta H_i^{+\,\top}
\frac{d\theta}{d\tau}
\nonumber\\
&=
-
\nabla_\theta H_i^{+\,\top}
\nabla_\theta
\mathcal{R}_{\mathrm{TE},i}
\nonumber\\
&=
-
2\lambda_{\mathrm{ent}}
\left(
H_i^{+}-H^\star
\right)
\left\|
\nabla_\theta H_i^{+}
\right\|_2^2.
\label{eq:appendix_restoring_proof}
\end{align}
Consequently, whenever
\(
\nabla_\theta H_i^{+}\neq 0
\),
\begin{equation}
H_i^{+}<H^\star
\quad\Longrightarrow\quad
\frac{dH_i^{+}}{d\tau}>0,
\end{equation}
and
\begin{equation}
H_i^{+}>H^\star
\quad\Longrightarrow\quad
\frac{dH_i^{+}}{d\tau}<0.
\end{equation}
The entropy gradient generated by the regularizer therefore points toward
the target from either side.

This result describes only the component induced by the entropy penalty.
For the complete objective, a stationary point satisfies
\begin{equation}
\nabla_\theta
\mathcal{L}_{\mathrm{DPO}}(\theta)
+
2\lambda_{\mathrm{ent}}
\mathbb{E}_{i\sim\mathcal{D}}
\left[
\left(
H_i^{+}-H^\star
\right)
\nabla_\theta H_i^{+}
\right]
=
0.
\label{eq:appendix_full_stationarity}
\end{equation}
Equation~\eqref{eq:appendix_full_stationarity} does not generally require
$H_i^{+}=H^\star$ for each example.
The proposed objective is therefore a soft entropy anchor rather than an
exact entropy-matching constraint.

\subsection{Gradient with Respect to Policy Logits}

We now examine how the regularizer changes the token distribution.
For clarity, we omit the example and position subscripts temporarily.
Let $z_v$ be the logit associated with vocabulary symbol $v$, and let
\begin{equation}
p_v
=
\frac{\exp(z_v)}
{\sum_{u\in\mathcal{V}}\exp(z_u)}.
\end{equation}
The entropy of this categorical distribution is
\begin{equation}
h
=
-\sum_{u\in\mathcal{V}}p_u\log p_u.
\end{equation}

\begin{lemma}[Entropy gradient with respect to logits]
\label{lem:entropy_logit_gradient}
For every vocabulary symbol $v$,
\begin{equation}
\frac{\partial h}{\partial z_v}
=
-p_v
\left(
\log p_v+h
\right).
\label{eq:entropy_logit_gradient}
\end{equation}
\end{lemma}

\begin{proof}
The softmax Jacobian is
\begin{equation}
\frac{\partial p_u}{\partial z_v}
=
p_u
\left(
\mathbb{I}[u=v]-p_v
\right).
\end{equation}
Differentiating the entropy yields
\begin{align}
\frac{\partial h}{\partial z_v}
&=
-
\sum_{u\in\mathcal{V}}
\left(
\log p_u+1
\right)
\frac{\partial p_u}{\partial z_v}
\nonumber\\
&=
-
p_v(\log p_v+1)
+
p_v
\sum_{u\in\mathcal{V}}
p_u(\log p_u+1).
\end{align}
Using
\(
\sum_u p_u\log p_u=-h
\)
and
\(
\sum_u p_u=1
\),
we obtain
\begin{align}
\frac{\partial h}{\partial z_v}
&=
-
p_v(\log p_v+1)
+
p_v(1-h)
\nonumber\\
&=
-
p_v(\log p_v+h).
\end{align}
\end{proof}

For the $i$-th preferred response,
\begin{equation}
H_i^{+}
=
\frac{1}{T_i^{+}}
\sum_{t=1}^{T_i^{+}}h_{i,t}.
\end{equation}
Combining Lemma~\ref{lem:entropy_logit_gradient} with the chain rule gives
the exact target-entropy gradient:
\begin{equation}
\boxed{
\frac{
\partial\mathcal{R}_{\mathrm{TE},i}
}{
\partial z_{i,t,v}
}
=
-
\frac{
2\lambda_{\mathrm{ent}}
\left(
H_i^{+}-H^\star
\right)
}{
T_i^{+}
}
p_{i,t,v}
\left(
\log p_{i,t,v}+h_{i,t}
\right).
}
\label{eq:target_entropy_logit_gradient}
\end{equation}

Equation~\eqref{eq:target_entropy_logit_gradient} shows that the regularizer
acts on the complete vocabulary distribution, rather than only on the
observed preferred token.
When $H_i^{+}<H^\star$, gradient descent decreases logits satisfying
\begin{equation}
p_{i,t,v}
>
\exp(-h_{i,t}),
\end{equation}
and increases logits satisfying the reverse inequality.
Locally, this reduces the dominance of relatively high-probability symbols
and redistributes probability mass toward lower-probability symbols.
When $H_i^{+}>H^\star$, the direction reverses and the distribution is
encouraged to become sharper.

As a consistency check, the entropy gradient is invariant to adding a
constant to every logit:
\begin{equation}
\sum_{v\in\mathcal{V}}
\frac{\partial h}{\partial z_v}
=
-
\sum_v p_v\log p_v
-
h\sum_v p_v
=
0.
\end{equation}

\section{Additional Properties of the Target-Entropy Objective}
\label{app:objective_properties}

\subsection{Mean--Dispersion Decomposition}

The implemented objective applies the quadratic penalty separately to each
response before taking the mini-batch mean.
Let $\mathcal{B}$ be a mini-batch of size $B$, and define
\begin{equation}
\overline{H}_{\mathcal{B}}
=
\frac{1}{B}
\sum_{i\in\mathcal{B}}H_i^{+}.
\end{equation}

\begin{lemma}[Mean--dispersion decomposition]
\label{lem:mean_dispersion}
The empirical target-entropy penalty satisfies
\begin{align}
\frac{1}{B}
\sum_{i\in\mathcal{B}}
\left(
H_i^{+}-H^\star
\right)^2
&=
\frac{1}{B}
\sum_{i\in\mathcal{B}}
\left(
H_i^{+}-\overline{H}_{\mathcal{B}}
\right)^2
\nonumber\\
&\quad+
\left(
\overline{H}_{\mathcal{B}}-H^\star
\right)^2.
\label{eq:mean_dispersion_decomposition}
\end{align}
\end{lemma}

\begin{proof}
Write
\[
H_i^{+}-H^\star
=
\left(
H_i^{+}-\overline{H}_{\mathcal{B}}
\right)
+
\left(
\overline{H}_{\mathcal{B}}-H^\star
\right)
\]
and expand the square.
The cross term vanishes because
\[
\sum_{i\in\mathcal{B}}
\left(
H_i^{+}-\overline{H}_{\mathcal{B}}
\right)
=
0.
\]
\end{proof}

The first term in
Equation~\eqref{eq:mean_dispersion_decomposition} is the empirical variance
of the response-level entropies, and the second term measures the deviation
of their mean from the target.
Thus, the per-example penalty discourages both a globally shifted mean and
extreme response-level deviations.
This interpretation does not imply that all individual responses attain the
same entropy, since the DPO gradients and the entropy gradients are optimized
jointly.

\subsection{Square of an Average versus Average of Squares}

Our objective first averages token entropies within a response and then
applies the quadratic penalty:
\begin{equation}
\left(
\frac{1}{T_i^{+}}
\sum_{t=1}^{T_i^{+}}
h_{i,t}
-
H^\star
\right)^2.
\label{eq:appendix_square_average}
\end{equation}
This differs from the token-wise alternative
\begin{equation}
\frac{1}{T_i^{+}}
\sum_{t=1}^{T_i^{+}}
\left(
h_{i,t}-H^\star
\right)^2.
\label{eq:appendix_average_squares}
\end{equation}
Indeed,
\begin{align}
\frac{1}{T_i^{+}}
\sum_{t=1}^{T_i^{+}}
\left(
h_{i,t}-H^\star
\right)^2
&=
\left(
H_i^{+}-H^\star
\right)^2
\nonumber\\
&\quad+
\frac{1}{T_i^{+}}
\sum_{t=1}^{T_i^{+}}
\left(
h_{i,t}-H_i^{+}
\right)^2.
\label{eq:token_variance_decomposition}
\end{align}
The token-wise alternative therefore contains an additional within-response
variance penalty.
It would encourage every token position to have similar uncertainty.
In contrast, \textsc{TE-DPO} constrains only the trajectory-level average,
allowing intrinsically easy and difficult positions to retain different
predictive entropies.

\subsection{Entropy Range and Length Normalization}

For a vocabulary of size $|\mathcal{V}|$, every token-level entropy obeys
\begin{equation}
0
\leq
h_{i,t}
\leq
\log|\mathcal{V}|.
\end{equation}
Consequently,
\begin{equation}
0
\leq
H_i^{+}
\leq
\log|\mathcal{V}|.
\end{equation}
The lower bound is achieved by a point-mass distribution, while the upper
bound is achieved by the uniform distribution.

Using the token average
\(
T_i^{+^{-1}}\sum_t h_{i,t}
\)
prevents the entropy statistic from growing mechanically with response
length.
It does not make the statistic independent of length in a causal sense,
because longer responses may visit different contexts; it only removes the
direct additive scaling that would arise from using summed entropy.

\section{Training Algorithm and Implementation Details}
\label{app:implementation}

Algorithm~\ref{alg:te_dpo} summarizes mini-batch training.
The policy forward pass follows standard DPO training and returns both
sequence log-probabilities and token logits.
Reference sequence log-probabilities may be computed online using the frozen
reference policy or loaded from a cache.

\begin{algorithm}[t]
\caption{Mini-Batch Training of \textsc{TE-DPO}}
\label{alg:te_dpo}
\begin{algorithmic}[1]
\Require Preference dataset
$\mathcal{D}=\{(x_i,y_i^{+},y_i^{-})\}_{i=1}^{N}$;
policy $\pi_\theta$; fixed reference policy $\pi_{\mathrm{ref}}$;
DPO scale $\beta$; target entropy $H^\star$;
regularization coefficient $\lambda_{\mathrm{ent}}$
\For{each mini-batch $\mathcal{B}\subset\mathcal{D}$}
    \State Run the policy on the preferred and rejected sequences
    \State Obtain
    $\log\pi_\theta(y_i^{+}\mid x_i)$,
    $\log\pi_\theta(y_i^{-}\mid x_i)$,
    and preferred-response logits
    \State Obtain the corresponding frozen-reference log-probabilities
    \For{each example $i\in\mathcal{B}$}
        \State Compute the DPO margin
        \[
        \Delta_{\theta,i}
        =
        \log\frac{\pi_\theta(y_i^{+}\mid x_i)}
                 {\pi_{\mathrm{ref}}(y_i^{+}\mid x_i)}
        -
        \log\frac{\pi_\theta(y_i^{-}\mid x_i)}
                 {\pi_{\mathrm{ref}}(y_i^{-}\mid x_i)}
        \]
        \State Align the policy logits with their next-token targets
        \State Select valid preferred-completion positions using the
        completion mask
        \State Compute
        \[
        h_{i,t}
        =
        -\sum_{v\in\mathcal{V}}
        p_{i,t,\theta}(v)
        \log p_{i,t,\theta}(v)
        \]
        \State Compute the masked response average
        \[
        H_i^{+}
        =
        \frac{
        \sum_t m_{i,t}^{+}h_{i,t}
        }{
        \sum_t m_{i,t}^{+}
        }
        \]
        \State Compute the per-example loss
        \[
        \mathcal{L}_i
        =
        -\log\sigma(\beta\Delta_{\theta,i})
        +
        \lambda_{\mathrm{ent}}
        (H_i^{+}-H^\star)^2
        \]
    \EndFor
    \State Update $\theta$ using
    $\frac{1}{|\mathcal{B}|}\sum_{i\in\mathcal{B}}\mathcal{L}_i$
\EndFor
\end{algorithmic}
\end{algorithm}

\subsection{Masked Entropy Computation}

Let the preferred-response logits have shape
\[
\bm{Z}^{+}
\in
\mathbb{R}^{B\times L^{+}\times|\mathcal{V}|},
\]
where $B$ is the mini-batch size and $L^{+}$ is the padded preferred
sequence length.
After shifting the logits to align with next-token predictions, define
\begin{align}
\bm{Q}^{+}
&=
\log\operatorname{softmax}
\left(
\bm{Z}^{+}
\right),
\\
\bm{P}^{+}
&=
\exp
\left(
\bm{Q}^{+}
\right).
\end{align}
The token-level entropy tensor is
\begin{equation}
\bm{E}^{+}
=
-
\sum_{v\in\mathcal{V}}
P^{+}_{:,:,v}
Q^{+}_{:,:,v}
\in
\mathbb{R}^{B\times L^{+}}.
\end{equation}

Let
\(
\bm{M}^{+}\in\{0,1\}^{B\times L^{+}}
\)
be the preferred-completion mask.
Prompt positions and padding positions have mask value zero.
The per-example response entropy is
\begin{equation}
\bm{H}^{+}
=
\frac{
\sum_{t}
M^{+}_{:,t}E^{+}_{:,t}
}{
\sum_t M^{+}_{:,t}
}
\in
\mathbb{R}^{B}.
\label{eq:appendix_masked_entropy}
\end{equation}
We assume every training response contains at least one valid completion
token.

The corresponding implementation can be expressed as:







\begin{lstlisting}[language=Python, basicstyle=\scriptsize\ttfamily, breaklines=true, columns=fullflexible]
logp = log_softmax(chosen_logits, dim=-1)
p = exp(logp)
tok_ent = -(p * logp).sum(-1)
resp_ent = ((tok_ent * mask).sum(-1)
            / mask.sum(-1))
dpo = -logsigmoid(beta * pref_margin)
loss_i = dpo + ent_coef * (resp_ent - tgt_ent).square()
loss = loss_i.mean()
\end{lstlisting}

The completion mask must be shifted consistently with the next-token logits.
The quadratic operation is applied to each response-level scalar before the
mini-batch reduction.
No entropy is computed from the reference-policy logits, and rejected
response entropy does not enter the proposed objective.

\subsection{Computational Cost}

Standard DPO already computes policy logits for preferred and rejected
sequences.
\textsc{TE-DPO} therefore does not require an additional policy forward pass
or an additional reference-model forward pass.
For a mini-batch $\mathcal{B}$, the added entropy calculation has
element-wise complexity
\begin{equation}
\mathcal{O}
\left(
\sum_{i\in\mathcal{B}}
T_i^{+}
|\mathcal{V}|
\right),
\end{equation}
corresponding to a vocabulary-wise probability transformation and reduction
over valid preferred-completion positions.

The asymptotic cost of the transformer forward and backward passes remains
unchanged, although the vocabulary-wide entropy operation introduces an
additional constant computational and memory cost.
Empirical wall-clock time, throughput, and peak-memory comparisons should be
reported together with the experimental implementation details rather than
inferred solely from this asymptotic analysis.
\section{Response-Level versus Token-Level Entropy Regularization}
\label{app:add_aggregation}

We additionally examine the implementation choice of aggregating entropy over a response before applying regularization. The comparison variant imposes an entropy floor at individual token positions, whereas \textsc{TE-DPO} penalizes the deviation of the response-average entropy from a target. Table~\ref{tab:add_aggregation} shows higher LC scores for the response-level implementation in both listed comparisons, favoring this design in the tested configurations. The comparison mixes single-run results and a multi-seed mean, and changes both aggregation level and penalty shape. It is therefore an exploratory comparison of implementations rather than a matched test isolating aggregation alone.


\section{Direction of Entropy Regularization}
\label{app:add_direction}

To examine whether the direction of entropy regulation matters, we compare \textsc{TE-DPO} with entropy-increasing, entropy-decreasing, and preferred-response likelihood objectives in an additional Llama study. Table~\ref{tab:add_direction} shows that both \textsc{TE-DPO} and linear entropy maximization improve LC relative to the DPO run in this group, while entropy minimization lowers it. The preferred-response likelihood regularizer gives a smaller improvement than the two entropy-increasing objectives. These observations support increasing preferred-response entropy in the evaluated Llama setting. They provide exploratory mechanism evidence without establishing that finite two-sided targeting is the unique source of the gain.


\section{Strength of Linear Entropy Regularization}
\label{app:add_strength}

The Mistral strength study further shows that the effect of one-sided entropy promotion depends on its coefficient. Linear entropy maximization increases LC from 18.37 for DPO to 18.85 at $\alpha=0.05$, but the score decreases to 17.28 at $\alpha=0.2$ and 4.59 at $\alpha=0.5$. Thus, stronger entropy promotion is not uniformly beneficial in this setting. This observation motivates evaluating entropy regularization together with preference performance, rather than treating uncertainty as a quantity to increase without qualification.

\begin{table}[htbp]
\centering
\small
\setlength{\tabcolsep}{3pt}
\caption{Additional Mistral study of the linear entropy-maximization coefficient. Results use the DPO comparison within this experiment group.}
\label{tab:add_strength}
\begin{tabular}{lr}
\toprule
Setting & LC \\
\midrule
DPO & 18.37 \\
\makecell[l]{Linear entropy maximization,\\$\alpha=0.05$} & 18.85 \\
\makecell[l]{Linear entropy maximization,\\$\alpha=0.2$} & 17.28 \\
\makecell[l]{Linear entropy maximization,\\$\alpha=0.5$} & 4.59 \\
\bottomrule
\end{tabular}
\end{table}

\section{Evaluation and Metric Definitions}
\label{app:add_protocol}

For the additional results summarized here, LC is computed using the project's implementation of the official length-controlled win-rate function, with judgments from four Qwen-family models on 805 prompts. Using this scoring function does not imply use of the official AlpacaEval annotator. Accordingly, these scores should be interpreted within the stated judging protocol rather than directly ranked against published scores obtained with different annotators.

\section{Additional Discussion of Design and Generation Diagnostics}
\label{app:add_discussion}

\paragraph{Token-level preference optimization.}
Token-level methods provide finer control over preference learning.
TDPO introduces token-level forward-KL control to balance alignment and
 generation diversity \citep{zeng2024token}.
Ra-DPO uses nested risk measures and a sequential risk ratio to regulate
 drift from the reference policy \citep{zhang2025risk}.
ConfPO selects preference-critical tokens using the training policy's
 confidence \citep{yoon2025confpo}.
\textsc{TE-DPO} instead retains the response-level DPO preference score
and regularizes predictive entropy averaged over a preferred response.
It uses token-level distributions to compute the statistic, while applying
the target penalty at the response level.

\paragraph{Target entropy and objective scope.}
Target-entropy adjustment also has precedents in maximum-entropy
reinforcement learning. SAC's automatic temperature tuning is derived
from a minimum expected entropy constraint, with temperature acting as a
 dual variable \citep{haarnoja2018sacapplications}.
Our formulation uses a fixed coefficient and a two-sided quadratic penalty
on teacher-forced preferred-response entropy, transferring entropy
targeting to this response-aggregated preference-learning setting.

Retaining the DPO loss does not imply that adding the entropy penalty
preserves its minimizers. At $\lambda_{\mathrm{ent}}=0$, the objective
reduces to DPO; otherwise, we optimize the regularized objective.
Our analysis characterizes the regularizer's restoring effect rather
than establishing global optimality of the joint neural-network objective.

\paragraph{Restoring dynamics.}
Under this regularizer-alone gradient flow, the restoring effect is strict
away from the target when $\lambda_{\mathrm{ent}}>0$ and
$\nabla_\theta H_i^{+}\neq 0$.

\paragraph{Generation diagnostics.}
Length-controlled evaluation reduces a major source of judge bias, but it is
also useful to inspect generation statistics directly. We therefore examine
lexical diversity, repetition, and response length in an additional
generation analysis. Table~\ref{tab:add_diversity} reports Distinct-2
\citep{li2016diversity}, type-token ratio (TTR), the four-gram repetition
statistic Rep4, and mean output length in words. \textsc{TE-DPO} has higher
Distinct-2 and TTR and lower Rep4 on both backbones. Average output length is
nearly unchanged on Mistral and slightly lower on Llama. The observed
diversity gains are therefore not accompanied by increased average response
length. These diagnostics complement the preference scores by showing
improved lexical variety and lower repetition in the evaluated outputs.

\NineAddition{
\section{Re-scoring and Seed-Level Statistical Analysis}
\label{app:add_rescored_statistics}

Table~\ref{tab:add_rescored_statistics} reports re-scored, four-seed LC
summaries from the same generated outputs used in Table~\ref{tab:main_results}.
\textsc{TE-DPO} has a higher mean LC than DPO and RE-PO on both backbones,
giving positive mean differences in all four comparisons. The reported
one-sided $p$-values range from 0.0387 to 0.0686; only Llama versus RE-PO
meets the unadjusted 0.05 threshold. Judge-specific instruction-level
paired bootstrap analyses yield 15 positive directions and one tie across
16 combinations. These observations support directional consistency,
not 15 significant judge-level results or four significant seed-level
comparisons. The analysis reuses the main-experiment generated outputs
and complements the original reported scores without replacing them.

\begin{table}[htbp]
\centering
\small
\setlength{\tabcolsep}{3pt}
\caption{Re-scored four-seed LC summaries from the same generated outputs
as Table~\ref{tab:main_results}. Baseline names follow the original
manuscript. Reported $p$-values are one-sided; the 0.05 threshold is
unadjusted. Bold denotes the larger mean LC in each comparison.}
\label{tab:add_rescored_statistics}
\begin{tabular}{llrrr}
\toprule
Backbone & Baseline & \makecell{TE-DPO\\LC mean} & \makecell{Baseline\\LC mean} & $p$ \\
\midrule
Mistral & DPO & \textbf{19.16} & 18.47 & 0.0686 \\
Mistral & RE-PO & \textbf{19.16} & 18.44 & 0.0626 \\
Llama & DPO & \textbf{27.05} & 26.32 & 0.0682 \\
Llama & RE-PO & \textbf{27.05} & 26.23 & 0.0387 \\
\bottomrule
\end{tabular}
\end{table}
}

\clearpage
\section{Details on Reproducibility}
\label{app:responsible_nlp}

This section documents the data and model resources, computational budget,

\subsection{Data and Model Assets}
\label{app:responsible_assets}

Following the on-policy preference-tuning settings of
\citet{meng2024simpo}, we use the released
\texttt{mistral-instruct-ultrafeedback} and
\texttt{llama3-ultrafeedback-armorm} preference datasets for the respective
backbones. Their prompts originate from UltraFeedback
\citep{cui2023ultrafeedback}. These resources contain instruction-following
and general-assistance tasks; the upstream UltraFeedback data card identifies
English as its language. Evaluation uses the 805 AlpacaEval~2 prompts
\citep{dubois2024length}.

Table~\ref{tab:responsible_assets} records the licenses stated by the linked
public resources. Data and evaluation code are listed separately because
they have different licenses. The Mistral preference dataset does not
currently declare a separate license in its public repository; we therefore
do not infer its license from that of the upstream UltraFeedback dataset.

\begin{table}[htbp]
\centering
\small
\setlength{\tabcolsep}{3pt}
\caption{Data and model resources. Linked names point to the public data cards,
model cards, or code repository. License labels refer to those releases.}
\label{tab:responsible_assets}
\begin{tabular}{@{}p{0.52\columnwidth}p{0.44\columnwidth}@{}}
\toprule
Resource & Stated license \\
\midrule
\href{https://huggingface.co/datasets/openbmb/UltraFeedback}{UltraFeedback (upstream)} & MIT \\
\href{https://huggingface.co/datasets/princeton-nlp/mistral-instruct-ultrafeedback}{\texttt{mistral-instruct-}\newline\texttt{ultrafeedback}} & Not separately declared \\
\href{https://huggingface.co/datasets/princeton-nlp/llama3-ultrafeedback-armorm}{\texttt{llama3-ultrafeedback-}\newline\texttt{armorm}} & MIT \\
\href{https://huggingface.co/datasets/tatsu-lab/alpaca_eval}{AlpacaEval data} & CC BY-NC 4.0 \\
\href{https://github.com/tatsu-lab/alpaca_eval}{AlpacaEval code} & Apache 2.0 \\
\href{https://huggingface.co/mistralai/Mistral-7B-Instruct-v0.2}{Mistral-7B-Instruct-v0.2} & Apache 2.0 \\
\href{https://huggingface.co/meta-llama/Meta-Llama-3-8B-Instruct}{Meta-Llama-3-8B-Instruct} & Meta Llama 3 Community License \\
\bottomrule
\end{tabular}
\end{table}

The two training backbones have approximately 7B and 8B parameters.
For the automatic judges,
\href{https://huggingface.co/Qwen/Qwen2.5-72B/blob/main/LICENSE}{Qwen2.5-72B}
is distributed under the Qwen License Agreement, whereas the
\href{https://huggingface.co/Qwen/Qwen3-32B/blob/main/LICENSE}{official Qwen3 releases}
use Apache 2.0. The judge names and quantization labels are reported in
Section~\ref{sec:experimental_setup}; exact checkpoint identifiers and
inference configurations will be documented with the released evaluation code.

\subsection{Computing Infrastructure and Budget}
\label{app:responsible_compute}

Experiments were executed as independent jobs on the available NVIDIA B200
GPUs, without multi-GPU distributed parallelism. The estimated total budget
is approximately 5,760 GPU-hours, including the main training experiments,
hyperparameter tuning, supplementary experiments, response generation, and
LLM-judge evaluation (Table~\ref{tab:responsible_compute}). This is the
cumulative device time across runs rather than the elapsed wall-clock time
of the project or the cost of a single \textsc{TE-DPO} training run.
We report this computational budget without an energy-consumption or
carbon-emissions estimate.

\begin{table}[htbp]
\centering
\small
\setlength{\tabcolsep}{3pt}
\caption{Computational resources and estimated aggregate budget.}
\label{tab:responsible_compute}
\begin{tabular}{@{}p{0.30\columnwidth}p{0.66\columnwidth}@{}}
\toprule
Item & Configuration or scope \\
\midrule
Accelerator & NVIDIA B200 GPUs \\
Execution & Independent runs; no multi-GPU distributed parallelism \\
Total budget & Approximately 5,760 GPU-hours \\
Included work & Training, hyperparameter tuning, supplementary experiments, generation, and judge evaluation \\
\bottomrule
\end{tabular}
\end{table}

\subsection{Training and Reproducibility}
\label{app:responsible_training}

Following established preference-tuning settings \citep{meng2024simpo},
we use a controlled configuration for fair comparison of the preference
objectives. Within each backbone, methods share the model initialization,
preference data, data order, generic optimization settings, and training
budget unless otherwise specified. DPO and \textsc{TE-DPO} also share the
same frozen reference policy. This controls the major experimental factors
while allowing each objective to retain its method-specific parameters.

The reported setup uses full-parameter fine-tuning with a learning rate of
$5\times10^{-7}$, an effective batch size of 64, a maximum training sequence
length of 1024, and a DPO scaling coefficient $\beta=0.01$.
Robustness experiments use seeds $\{1,2,3,4\}$.
The target entropy $H^\star$ and coefficient $\lambda_{\mathrm{ent}}$ are
selected on held-out development evaluations and then fixed for the main
experiments. Appendix~\ref{app:implementation} gives the training algorithm
and masked entropy computation. The code release will include the training
and evaluation configurations and environment information needed to
reproduce the reported settings.

\subsection{Evaluation and Statistical Reporting}
\label{app:responsible_evaluation}

All methods use the same greedy decoding configuration on the 805
AlpacaEval~2 prompts. Reference-based evaluation compares the generated
responses with GPT-4-Turbo reference responses, using four local Qwen
judges. Main-table scores are averaged across judges and then across
training seeds. Direct head-to-head evaluation swaps candidate order,
producing approximately 1,610 judgments per comparison, and averages the
two orders to reduce position bias.

Using the official LC computation does not imply using the official
AlpacaEval annotator; Appendix~\ref{app:add_protocol} specifies this
protocol distinction. Additional single-run ablations and comparisons
mixing single runs with multi-seed means are identified in the experimental
descriptions and captions.
Appendix~\ref{app:add_rescored_statistics} reports the re-scoring analysis
of the same generated outputs, distinguishing positive directions from
statistical significance.

\subsection{Responsible Use and Data Handling}
\label{app:responsible_use}

This study uses existing preference datasets and automatic LLM judges;
we do not collect additional human annotations. Its intended use is
research on preference optimization and instruction-following.
Existing data and models may retain social biases, personal information,
or offensive content. We do not claim that improved preference scores
establish factual reliability, fairness, or safe deployment, or that the
resources have undergone an additional privacy or toxicity audit in this
study. Downstream applications should assess these properties in their
intended use setting. The scope of the empirical findings is discussed
in the Limitations section.

\subsection{Artifact Availability and AI Assistance}
\label{app:responsible_release}

We plan to publicly release all project code and trained model weights,
together with the corresponding training and evaluation configurations.
The release will include license information and preserve the applicable
conditions of the underlying data and base models. In particular,
Llama-derived weights remain subject to the Meta Llama 3 Community
License terms.

AI assistants were used to help organize and edit the manuscript,
polish its language, format the LaTeX source, and locate source documentation.
The authors are responsible for the experimental results, verification of
citations and license information, and the final manuscript.

\end{document}